\documentclass[10pt,twocolumn,letterpaper]{article}

\usepackage[pagenumbers]{preprint}

\usepackage{amsthm}
\usepackage{multirow}

\newtheorem{proposition}{Proposition}
\newtheorem{corollary}{Corollary}
\newtheorem{lemma}{Lemma}
\newcommand{\parahead}[1]{\smallskip\noindent\textbf{#1}}
\usepackage{listings}
\lstdefinestyle{prompt}{
  basicstyle=\footnotesize\ttfamily,
  columns=fullflexible,
  keepspaces=true,
  breaklines=true,
  breakatwhitespace=true,
  breakindent=1.5em,
  showstringspaces=false,
  frame=single,
  framerule=0.4pt,
  rulecolor=\color{gray!60},
  backgroundcolor=\color{gray!6},
  framesep=5pt,
  xleftmargin=5pt,
  xrightmargin=5pt,
  aboveskip=0pt,
  belowskip=0pt,
  literate={—}{{\textrm{\textemdash}}}1,
  moredelim=[s][\color{linkblue}]{\{}{\}},
  moredelim=[is][\color{linkblue}]{@@}{@@},
  moredelim=[is][\color{orange!75!black}]{!!}{!!},
  escapeinside={(*}{*)}
}

\usepackage{wrapfig}

\definecolor{linkblue}{rgb}{0.21,0.49,0.74}
\usepackage[pagebackref,breaklinks,colorlinks,allcolors=linkblue]
{hyperref}

\title{Credit Where Credit Is Due: Milestone-Guided Reinforcement Learning for Vision-Language-Action Models}

\author{Changhua Xu, En Yu, Junyu Xuan, Guangquan Zhang, Jie Lu\\
Australian Artificial Intelligence Institute (AAII), University of Technology Sydney (UTS)
}

\begin{document}

\maketitle
{\let\thefootnote\relax\footnotetext{Correspondence to: En Yu and Jie Lu.}}

\begin{abstract}

Reinforcement learning (RL) has emerged as an effective approach to post-training vision-language-action (VLA) models. However, coarse-grained task-outcome rewards leave intermediate achievements unrewarded in failed rollouts and provide delayed feedback in successful ones, limiting sample efficiency and complicating credit assignment. 
Therefore, we propose Every Step Counts (ESC), a milestone-guided framework for VLA post-training that rewards verified intermediate achievements at their completion times to enable learning from partial successes and reduce feedback delays.
Specifically, ESC defines milestones as verifiable intermediate achievements and adapts a milestone verifier to identify completed milestones and their completion times from multimodal rollout evidence. ESC assigns rewards at these times and adaptively shifts the learning emphasis toward milestones the policy completes less reliably. The resulting advantage estimates provide timely reinforcement for intermediate progress even in failed rollouts, enabling more effective use of partial successes and alleviating delayed credit assignment.
Extensive experiments across three VLA policies on LIBERO and RoboTwin~2.0 show that ESC achieves consistently strong success rates, surpassing the strongest baseline on LIBERO-Long with $\pi_{0.5}$ (+6.8\%) and RoboTwin~2.0 (+6.0\% on average). Learning-curve analysis further indicates improved sample efficiency and training stability. Project page: \url{https://jyugo-15.github.io/Every-Step-Counts/}.

\end{abstract}

\section{Introduction}
\label{sec:introduction}

Vision-Language-Action (VLA) models map visual observations and language instructions to robot actions, emerging as generalist policies for robotic manipulation~\cite{rt2,openvla,pi0,pi05}.
These models are typically adapted to downstream tasks through imitation learning, which requires costly expert demonstrations and is constrained by their quality and coverage~\cite{vlarl,SimpleVLARL,rl4vla}.
Reinforcement learning (RL) enables further policy improvement through direct interaction with the environment~\cite{vlarl,SimpleVLARL,rl4vla,pirl}.
However, existing RL methods for VLA post-training often rely on sparse task-outcome rewards, which provide limited guidance for intermediate decisions and hinder learning on long-horizon tasks~\cite{interactive,beacon,pirl,worldenv}.
\begin{figure*}[t]
    \centering
    \includegraphics[width=0.98\linewidth]{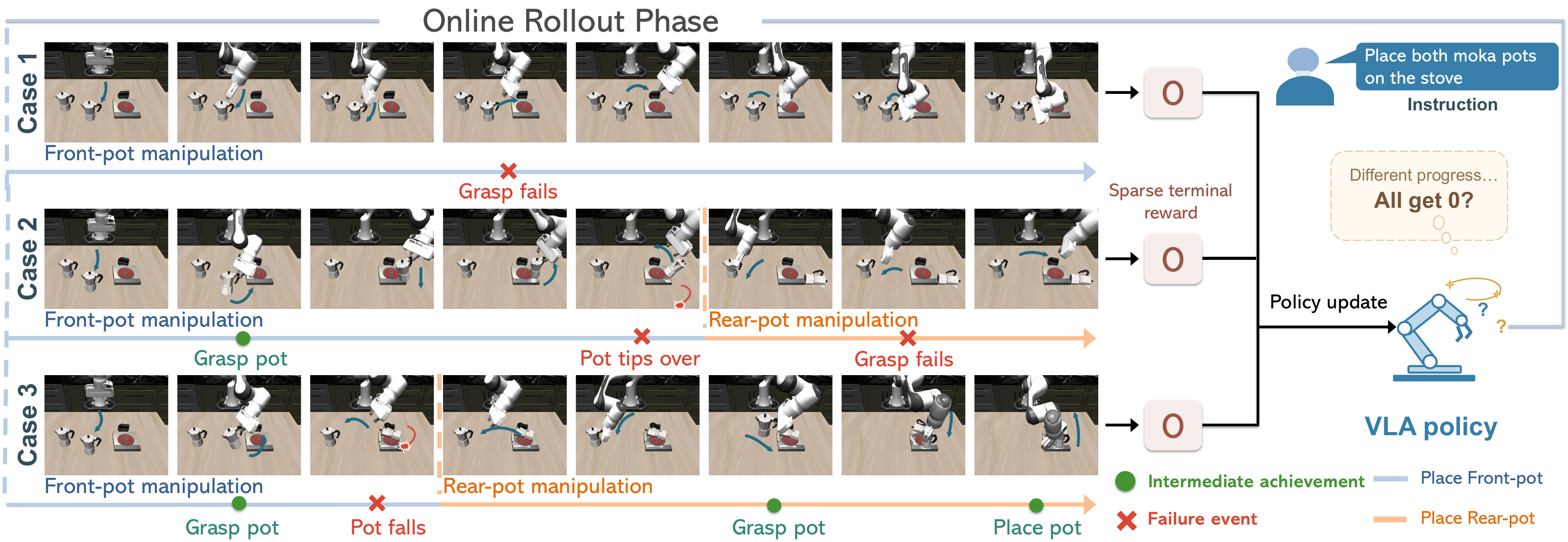}
    \caption{\textbf{Different intermediate achievements, identical terminal rewards.} Three rollouts of the same task—placing both moka pots on the stove—make different progress but all receive zero terminal reward because the overall task fails. Sparse terminal feedback does not explicitly distinguish these partial achievements, motivating milestone-level rewards.}
    \label{fig:motivation}
\end{figure*}
Sparse task-outcome rewards pose two key challenges for policy optimization.
The first is \emph{sample inefficiency}: as tasks become more challenging, successful rollouts may become rare, leaving limited reward signals for policy learning.
Yet failed rollouts may make different progress, while outcome rewards fail to distinguish them from complete failures.
For example, in the two-pot placement task shown in Figure~\ref{fig:motivation}, Case 1 makes no meaningful progress, whereas Case 2 successfully grasps the front pot and Case 3 further places the rear pot on the stove.
Consequently, these intermediate achievements receive no explicit positive reinforcement, limiting the policy's ability to learn from partial successes.
The second is \emph{delayed credit assignment}: even in successful rollouts, outcome rewards may arrive long after the actions that contribute to task success.
This delay makes it difficult to attribute credit to the relevant actions and selectively reinforce useful behaviors.
Our analysis of post-training $\pi_{0.5}$ on LIBERO-Long highlights the prevalence of partial successes and reward delays (Figure~\ref{fig:analysis}, Section~\ref{sec:motivation}).
Partial successes account for 27--58\% of sampled rollouts during training, while in successful rollouts, the median delay between intermediate achievement and the outcome reward is 40--60\% of the trajectory length.

These challenges raise a central question: how can we promptly reinforce the actions that advance the task progress?
A promising answer lies in the inherent structure of long-horizon manipulation tasks.
These tasks can be naturally decomposed into subtasks, such as opening a drawer and then retrieving the object inside, each representing a concrete step toward fulfilling a high-level instruction.
Prior VLA models use subtask reasoning to provide structured guidance for action generation~\cite{pi05,hirobot,ecot,cotvla}, demonstrating how task structure can inform policy behavior.
Inspired by these works, we shift the perspective from action generation to credit assignment, as subtask completions mark verifiable progress and offer a natural basis for crediting the actions that drive this progress.

Therefore, we propose \textbf{E}very \textbf{S}tep \textbf{C}ounts (\textbf{ESC}), an RL post-training framework for VLA models that uses verified subtask completions as milestones for intermediate reward assignment.
Specifically, through theoretical analysis of advantages induced by outcome-based supervision, we show that difficulty in completing remaining milestones can weaken reinforcement of achieved ones, while delaying rewards attenuates their direct contribution to advantage estimates.
Based on these findings, we design milestone rewards that provide feedback for intermediate achievements independently of overall task success and at their completion times.
ESC implements these rewards with a vision-language verifier that identifies milestone achievements for each rollout.
Furthermore, as the policy learns to complete some milestones more reliably than others, ESC adaptively reallocates a fixed reward budget toward those it completes less reliably, shifting the learning emphasis toward challenging subtasks. Together, milestone verification and adaptive reward allocation complement sparse outcome rewards with milestone-level feedback that dynamically adapts to the policy's ability.

Our main contributions are summarized as follows:

\begin{itemize}
\item We conduct an empirical investigation into outcome-based supervision in VLA post-training, revealing that partial successes and feedback delays are prevalent throughout training.
Our theoretical analysis further shows that difficulty in completing the remaining task limits the advantage signals available to reinforce intermediate achievements, while delaying rewards attenuates their direct contributions to advantage estimates.

\item We propose ESC, a milestone-guided framework that extends credit assignment beyond  outcome-based supervision.
By incorporating task structure, ESC enables policies to learn from intermediate achievements through temporally aligned and adaptively allocated rewards.

\item Comprehensive experiments with different policies ($\pi_0$, $\pi_{0.5}$, and OpenVLA-OFT) across two benchmarks (LIBERO and RoboTwin~2.0) show that ESC achieves the best performance in all settings, especially on LIBERO-Long with $\pi_{0.5}$, where it reaches 73.1\% success within 50 training steps and peaks at 88.0\%, compared with 66.2\% and 81.2\% for the strongest baseline.

\end{itemize}

\section{Related Work}
\label{sec:related_work}

\subsection{Vision-Language-Action Models}
\label{sec:related_vla}
Vision-Language-Action (VLA) models have advanced generalist robot learning~\cite{openvlaoft,xue2026see}, with representative models including RT-2~\cite{rt2}, OpenVLA~\cite{openvla}, and the $\pi$ series~\cite{pi0,pi05,RECAP}.
To support long-horizon execution, several works further decompose tasks into intermediate steps that bridge high-level instructions and low-level control.
Hi Robot~\cite{hirobot} and $\pi_{0.5}$~\cite{pi05} predict the current subtask in language to condition action generation; ECoT~\cite{ecot} grounds task plans in visual observations through embodied reasoning chains; and PrimitiveVLA~\cite{primitivevla} composes tasks from reusable motion primitives.
These methods exploit task structure to guide action generation, whereas ESC incorporates it into credit assignment during RL post-training.

\subsection{RL Post-Training for VLA Models}
\label{sec:related_online_rl}

Reinforcement learning (RL) enables pretrained VLA policies to refine their behavior using feedback from environmental interaction, and has been increasingly adopted for VLA post-training~\cite{vlarl,SimpleVLARL,rl4vla,pirl,rlinfvla}. VLA-RL applies PPO to optimize pretrained VLA policies~\cite{vlarl}, while SimpleVLA-RL investigates scalable online training and its benefits for data efficiency and generalization~\cite{SimpleVLARL}. RL4VLA systematically examines how RL post-training affects generalization~\cite{rl4vla}. Extending this line of research to flow-based policies, $\pi_{\texttt{RL}}$ develops online RL methods to post-train models such as $\pi_0$ and $\pi_{0.5}$~\cite{pirl}. DeepThinkVLA uses task-outcome rewards to jointly optimize reasoning and action generation~\cite{DeepThinkVLA}. Many of these approaches rely on sparse outcome rewards~\cite{SimpleVLARL,DeepThinkVLA,RECAP,vgas}. Building on these advances, our work focuses on intermediate reward design for VLA policy optimization.

\begin{figure}[t]
    \centering
    \captionsetup[sub]{skip=1pt}
    \begin{subfigure}[b]{0.501\linewidth}
        \includegraphics[width=\linewidth]{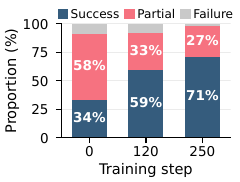}
        \captionsetup{margin={0.22\linewidth,0pt}}
        \caption{Sample distribution}
    \end{subfigure}\hfill
    \begin{subfigure}[b]{0.489\linewidth}
        \includegraphics[width=\linewidth]{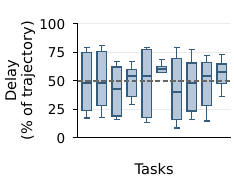}
        \captionsetup{margin={0.32\linewidth,0pt}}
        \caption{Reward delay}
    \end{subfigure}
    \caption{\textbf{Limitations of terminal rewards in long-horizon tasks.} \textbf{(a)} Partial successes receive no positive reward signal despite meaningful progress. \textbf{(b)} The terminal reward typically arrives half a trajectory later.}
    \label{fig:analysis}
\end{figure}

\subsection{Reward Design for Robotic Manipulation}
\label{sec:related_reward}
Traditional reward design for robotic manipulation relies on hand-crafted reward functions or manually specified task events~\cite{icarte2018,furelos2023}.
To reduce the need for task-specific reward design, recent work uses vision-language models to evaluate task progress from visual observations and task instructions~\cite{vlmrm,successvqa,gvl}.
Outcome-based methods~\cite{soar,aha, srpo}, such as SuccessVQA, formulate success assessment as visual question answering~\cite{successvqa}.
When applied at the trajectory level, these evaluations provide outcome feedback but limited supervision for intermediate actions.
Progress-estimation methods~\cite{robodopamine,densereward,r2vlm} provide finer-grained feedback by assessing how far execution has advanced~\cite{gvl,topreward,sarm}.
GVL prompts a vision-language model to assign progress scores to shuffled trajectory frames without task-specific training~\cite{gvl}, while TOPReward derives continuous signals from the model's probability of an affirmative response to a task-completion query~\cite{topreward}.
Some approaches further incorporate subgoal or stage structure into intermediate feedback: SARM predicts the current stage and the progress within it~\cite{sarm}; StARe-VLA provides stage-aligned rewards for preference optimization and PPO~\cite{starevla}.
Unlike these progress-based signals, ESC rewards verified milestone completions at their completion times and adapts reward allocation according to the policy's ability.

\section{Methodology}
\label{sec:method}
\begin{figure*}[t]
    \centering
    \includegraphics[width=1.0\linewidth]{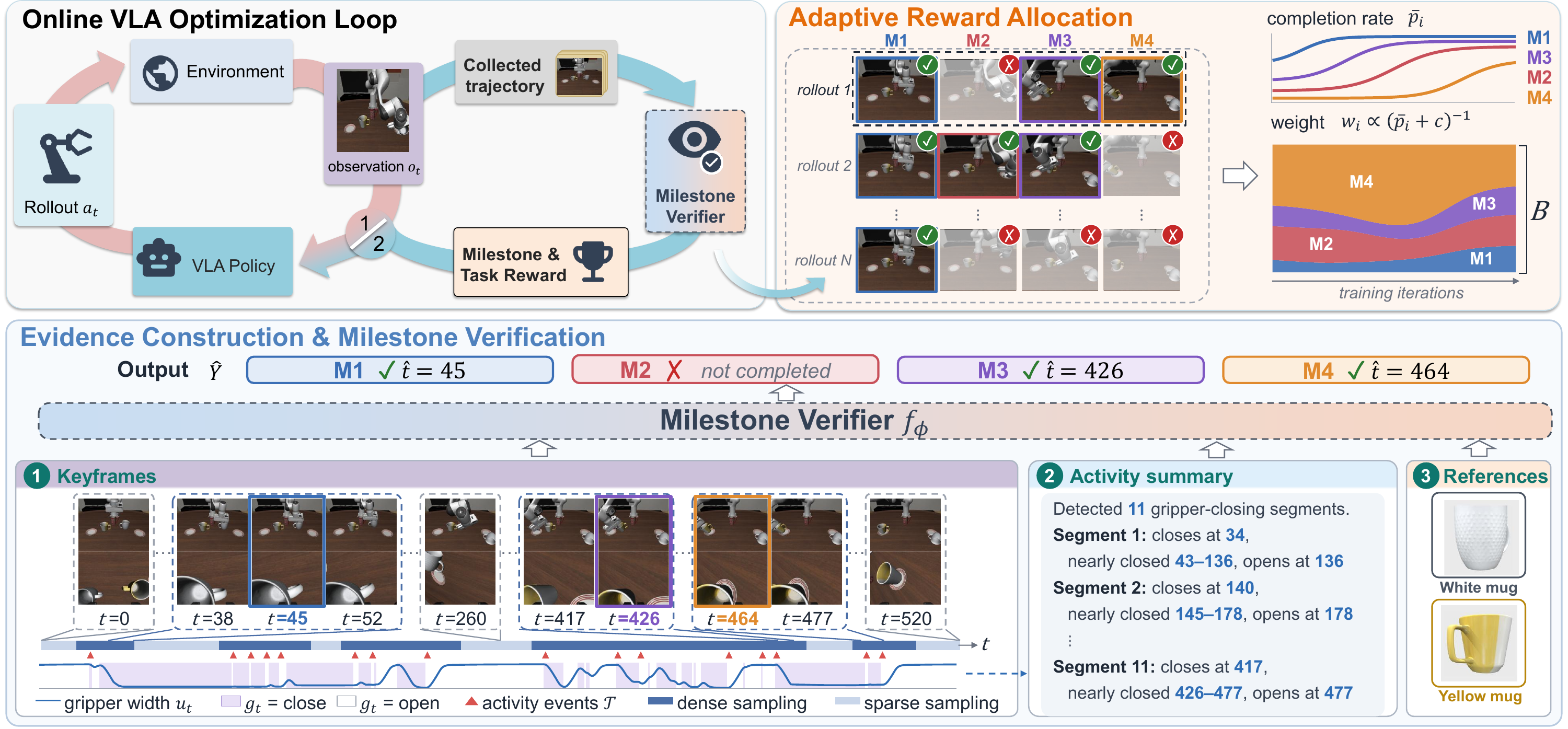}
\caption{\textbf{Overview of ESC.} Our framework comprises
    (i) an \textbf{online optimization loop} (top left) that alternates between (1) an interaction phase (red loop), where the VLA policy interacts with the environment to collect trajectories, and (2) an optimization phase (blue loop), where a milestone verifier checks each collected trajectory and the policy is optimized with milestone and task rewards;
    (ii) \textbf{evidence construction and milestone verification} (bottom), in which the verifier $f_\phi$ infers completed milestones and their completion times $\hat{t}$ from keyframes, an activity summary, and target-object references;
    and (iii) \textbf{adaptive reward allocation} (top right), which reallocates the milestone reward budget $B$ in inverse proportion to recent completion rates $\bar{p}_i$.}
\label{fig}
    \label{fig:framework}
\end{figure*}
\label{sec:data_generation}

\subsection{Preliminaries}
\label{sec:preliminary}

\parahead{Problem formulation.}
\label{sec:problem_formulation}
We model robotic manipulation as an MDP
$\mathcal{M}=(\mathcal{S},\mathcal{A},\mathcal{L},P_0,P,r,\gamma)$,
where $\mathcal{S}$, $\mathcal{A}$, and $\mathcal{L}$ denote
the state, action, and instruction spaces, respectively.
$P_0$ specifies the initial state distribution, $P$ describes
the transition dynamics, $r$ is the reward
function, and $\gamma\in[0,1)$ is the discount factor.

In this work, we use the robot's visual and proprioceptive observations
as the policy state $s_t$.
Given a task instruction $l\sim p_{\mathcal{L}}$, the VLA policy
samples an action or action chunk
$a_t\sim\pi_\theta(\cdot\mid s_t,l)$ at each decision step $t$.
The state then transitions to
$s_{t+1}\sim P(\cdot\mid s_t,a_t)$, and the policy receives
a reward $r_t$.
Starting from $s_0\sim P_0$, this interaction produces a rollout
$\tau=(s_0,a_0,\dots,s_T)$ of $T$ decision steps.
We denote  the interaction history up to step $t$ by $h_t=(l,s_0,a_0,\dots,s_t)$.

In the outcome-based setting considered in this work, the environment provides only a terminal reward $r_{T-1}=R(\tau)$, where $R(\tau)=1$ if the task succeeds and $0$ otherwise. The objective is to maximize the expected discounted return:
\begin{equation}
    J(\theta)
    =
    \mathbb{E}_{l\sim p_{\mathcal{L}},\,
    \tau\sim\pi_\theta(\cdot\mid l)}
    \left[
        \sum_{t=0}^{T-1}\gamma^t r_t
    \right].
    \label{eq:rl_objective}
\end{equation}

\parahead{Advantage estimation.}
Policy-gradient methods weight each action by an advantage estimate $\hat{A}_t$ that measures how much better $a_t$ is than expected. Two families of estimators are common. Critic-based methods such as PPO~\cite{ppo} learn a value function $V^\pi(h_t)=\mathbb{E}^\pi\big[\sum_{t'\ge t}\gamma^{t'-t}r_{t'}\,\big|\,h_t\big]$ and compute advantages with generalized advantage estimation (GAE)~\cite{gae}:

\begin{equation}
    \delta_t = r_t+\gamma V(h_{t+1})-V(h_t),
    \label{eq:td_residual}
\end{equation}
\begin{equation}
    \hat{A}_t
    = \sum_{j=0}^{T-1-t}(\gamma\lambda)^j\delta_{t+j},
    \label{eq:gae}
\end{equation}
where $\lambda\in[0,1]$ is the GAE trace-decay parameter, and $V$ is the critic's value estimate, with $V(h_T)=0$ for terminal states.
GAE estimates the advantage 
\begin{equation}
A^\pi(h_t,a_t)=Q^\pi(h_t,a_t)-V^\pi(h_t),
\label{advantage}
\end{equation}
where $Q^\pi(h_t,a_t)=\mathbb{E}^\pi\big[\sum_{t'\ge t}\gamma^{t'-t}r_{t'}\,\big|\,h_t,a_t\big]$.

Group-based methods such as GRPO~\cite{grpo} sample $G$ rollouts $\{\tau^{(g)}\}_{g=1}^{G}$ for the same task and assign the $i$-th rollout the advantage
\begin{equation}
    \hat{A}^{(i)}
    =\frac{R^{(i)}-\operatorname{mean}_g R^{(g)}}
    {\operatorname{std}_g R^{(g)}},
    \label{eq:grpo}
\end{equation}
where $R^{(g)}=R(\tau^{(g)})$, and the mean and standard deviation are computed over the $G$ rollouts in the group. 

\subsection{Empirical Observations}
\label{sec:motivation}
In this section, we quantify the partial progress made in failed rollouts and the feedback delay in successful rollouts.
Our analysis is based on rollouts sampled at different stages of GRPO post-training of $\pi_{0.5}$ on LIBERO-Long.

\parahead{Sample inefficiency.}
Figure~\ref{fig:analysis}(a) shows the distribution of sampled rollouts during training.
We categorize them into full successes that complete the task, partial successes that attain at least one intermediate achievement but fail the task, and complete failures with none~\cite{beacon}.
Although the task success rate rises from 34\% to 71\% during training, partial successes still account for a substantial fraction of rollouts, ranging from 27\% to 58\%.
Under outcome-based supervision, partial successes receive the same feedback as complete failures, limiting the policy's ability to learn from intermediate achievements and reducing sample efficiency.

\parahead{Delayed credit assignment.}
Even in successful rollouts, feedback for intermediate achievements remains temporally distant from the actions that produced them.
Figure~\ref{fig:analysis}(b) shows that the median delay from intermediate achievement to the outcome reward ranges from 40\% to 60\% of trajectory length across different tasks.
The feedback arrives after a long sequence of subsequent actions, weakening its temporal alignment with the actions responsible for intermediate achievements and complicating credit assignment.

Both phenomena arise from the coarse granularity of terminal feedback.
We next formalize intermediate achievements as the completion of semantic milestones and analyze these limitations in Section~\ref{sec:milestones}.

\subsection{Semantic Milestones and Analysis}
\label{sec:milestones}

\textbf{Milestone definition.}
For each task, we define a set of semantic milestones $\mathcal{M}_l = \{m_i\}_{i=1}^{K_l}$, each corresponding to a concrete manipulation achievement with an explicit completion criterion.
For each rollout, $c_i\in\{0,1\}$ indicates whether $m_i$ is completed, and $t_i$ denotes its completion time, with $t_i=\varnothing$ if $c_i=0$.
We call $m_j$ a necessary milestone if task success implies its completion.

\parahead{Reinforcing intermediate achievements.}
Under outcome-based supervision, feedback for actions that complete individual milestones depends on overall task success.
We analyze how a low probability of completing the rest of the task limits reinforcement of the actions that produce intermediate achievements.

\begin{proposition}
\label{prop:bottleneck}
Let $m_j$ be a necessary milestone.
Suppose that rewards are given only by the binary terminal outcome and that, at a history $h_t$, $\Pr^{\pi}(c_j=1\mid h_t,a_t)\le\varepsilon$ for almost every action $a_t\sim\pi(\cdot\mid h_t)$.
Then both $Q^{\pi}(h_t,a_t)$ and $V^{\pi}(h_t)$ lie in $[0,\varepsilon]$, and consequently
\[
    |A^{\pi}(h_t,a_t)|=|Q^{\pi}(h_t,a_t)-V^{\pi}(h_t)|\le\varepsilon
\]
for almost every such action.
\end{proposition}

Under the condition of Proposition~\ref{prop:bottleneck}, an action that completes another milestone $m_k$ still has a terminal-reward advantage bounded in magnitude by $\varepsilon$.
Milestone rewards decouple feedback for intermediate achievements from overall task success.
\begin{lemma}[Advantage decomposition]
\label{lem:milestone_advantage}
For a fixed policy $\pi$, let $A^\pi_{\mathrm{term}}$ denote the advantage under the terminal reward, and let $A^\pi_{\mathrm{aug}}$ denote the advantage after adding a fixed reward $w_k>0$ when $m_k$ is completed.
Then
\begin{equation}
    A^\pi_{\mathrm{aug}}(h_t,a_t)
    =
    A^\pi_{\mathrm{term}}(h_t,a_t)
    + w_k\Delta_k(h_t,a_t),
    \label{eq:milestone_advantage}
\end{equation}
where $\Delta_k$ is the advantage under a unit reward for completing milestone $m_k$.
\end{lemma}
Lemma~\ref{lem:milestone_advantage} shows that, even when the terminal-reward term is bounded in magnitude by $\varepsilon$ (Proposition~\ref{prop:bottleneck}), the milestone term $w_k\Delta_k$ provides an additional positive signal for actions that promote the completion of $m_k$ ($\Delta_k>0$). This leads to our first requirement: \emph{Identify the milestones completed in every rollout, including rollouts that fail the task.}

\parahead{Timing milestone rewards.}
Beyond identifying completed milestones, we analyze how reward timing affects credit assignment through its direct influence on GAE advantage estimates.

\begin{proposition}
\label{prop:timing}
For a fixed value estimate $V$, the GAE advantage in Eq.~\eqref{eq:gae} satisfies
\begin{equation}
    \frac{\partial\hat{A}_t}{\partial r_{t'}}=
    \begin{cases}
        (\gamma\lambda)^{t'-t}, & t\le t'\le T-1,\\
        0, & t'<t.
    \end{cases}
    \label{eq:reward_timing}
\end{equation}
\end{proposition}

Delaying the reward of a milestone completed at step $t_i$ to a later step $t'$ attenuates its direct contribution to the GAE advantages of actions responsible for completion by a factor of $(\gamma\lambda)^{t'-t_i}$.
Outcome rewards represent an extreme case, arriving after a median delay of about half the trajectory (Figure~\ref{fig:analysis}(b)).
Conversely, a reward assigned prematurely at $t'<t_i$ makes no direct contribution to the advantages of subsequent actions that may be necessary for completion. This leads to our second requirement: \emph{Identify when each milestone is completed and issue its reward accordingly to support timely credit assignment.}

For GRPO, failed rollouts within a group receive identical advantages regardless of intermediate progress, while all actions within each rollout share the same advantage.
All proofs are given in Appendix~\ref{sec:supp_proofs}.

To meet these requirements, ESC uses a vision-language verifier to identify milestone completions and localize their completion times (Section~\ref{sec:evidence_construction}), enabling temporally aligned rewards for intermediate achievements (Section~\ref{sec:reward_allocation}).

\subsection{Milestone Verification}
\label{sec:evidence_construction}

We formulate milestone verification as a trajectory-conditioned visual question answering (VQA)~\cite{antol2015vqa} problem: given a task instruction and milestone definitions, the verifier determines which milestones were completed during a rollout and when. To support accurate milestone verification and temporal localization, we construct a unified multimodal context comprising multiple sources of evidence: timestamped keyframes, a temporal summary of robot activity, and target-object references, as illustrated in Figure~\ref{fig:framework}.

\parahead{Milestone construction.}
We use Gemini~\cite{gemini} to generate candidate milestones from the task instruction and initial scene, then filter and refine them to ensure explicit, visually verifiable completion criteria.
Milestones cover grasping, placement, and device state changes such as a stove switching from off to on.
We exclude milestones such as \textsc{Reach}, for which a clear completion criterion is difficult to define.
The complete milestone lists are given in Appendix~\ref{sec:supp_milestones}.

\begin{table*}[t]
    \centering
    \small
    \setlength{\tabcolsep}{5pt}
    \newcommand{\gain}[1]{\textcolor{ForestGreen}{#1}}
    \caption{\textbf{Main results.} Highest task success rates (\%) reached by each method within the same training budget. Bold and underlined numbers denote the best and second-best results, and $\Delta$ gives the improvement of each method over the SFT policy.}
    \label{tab:main_results}
    \begin{tabular*}{\linewidth}{@{\extracolsep{\fill}}lccccccccccccc}
        \toprule
        & \multicolumn{8}{c}{LIBERO} & \multicolumn{5}{c}{RoboTwin} \\
        \cmidrule(lr){2-9}\cmidrule(lr){10-14}
        & \multicolumn{6}{c}{$\pi_0$} & \multicolumn{2}{c}{$\pi_{0.5}$} & \multicolumn{5}{c}{OpenVLA-OFT} \\
        \cmidrule(lr){2-7}\cmidrule(lr){8-9}\cmidrule(lr){10-14}
        Method & Spatial & Object & Goal & Long & Avg. & $\Delta$ & Long & $\Delta$ & \begin{tabular}[c]{@{}c@{}}Pick Dual\\Bottles\end{tabular} & \begin{tabular}[c]{@{}c@{}}Handover\\Block\end{tabular} & \begin{tabular}[c]{@{}c@{}}Stack\\Bowls Two\end{tabular} & Avg. & $\Delta$ \\
        \midrule
        SFT  & 64.8 & 73.6 & 52.0 & 52.8 & 60.8 & -- & 43.6 & -- & 29.0 & 33.0 & 30.0 & 30.7 & -- \\
        GRPO & 96.0 & \underline{98.0} & 79.0 & 72.6 & 86.4 & \gain{+25.6} & 79.0 & \gain{+35.4} & 47.0 & \underline{45.0} & 58.0 & 50.0 & \gain{+19.3} \\
        PPO  & \underline{96.2} & 97.8 & \textbf{87.2} & \underline{82.4} & \underline{90.9} & \gain{\underline{+30.1}} & \underline{81.2} & \gain{\underline{+37.6}} & \underline{64.0} & 43.0 & \underline{67.0} & \underline{58.0} & \gain{\underline{+27.3}} \\
        ESC (ours) & \textbf{96.6} & \textbf{99.2} & \textbf{87.2} & \textbf{83.4} & \textbf{91.6} & \gain{\textbf{+30.8}} & \textbf{88.0} & \gain{\textbf{+44.4}} & \textbf{65.0} & \textbf{55.0} & \textbf{72.0} & \textbf{64.0} & \gain{\textbf{+33.3}} \\
        \bottomrule
    \end{tabular*}
\end{table*}

\begin{figure*}[t]
    \centering
    \includegraphics[width=\linewidth]{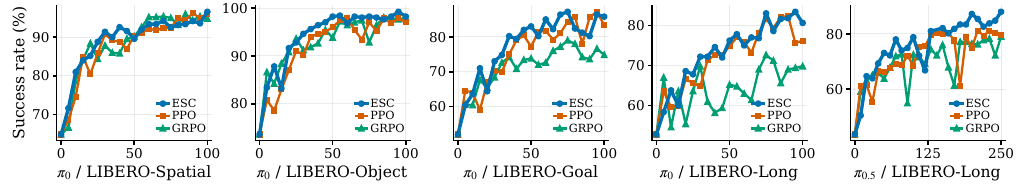}
    \caption{\textbf{Evaluation curves on LIBERO.} Success rates over training for $\pi_0$ on the four suites and for $\pi_{0.5}$ on LIBERO-Long, with step 0 showing the SFT policy. }
    \label{fig:main_curves}
\end{figure*}
\parahead{Evidence construction.}
A rollout contains hundreds of observations, and the evidence for milestone verification concentrates around robot--object interactions rather than spreading evenly over time.
Following activity-based keyframe extraction in robotic manipulation~\cite{arm,peract}, we locate potential interactions from robot signals.
Let $g_t$, $u_t$, and ${p}_t$ denote the gripper command, gripper width, and end-effector position.
We define the set of activity events as
\noindent\begin{equation}
\mathcal{T}
=
\{t \mid g_t \neq g_{t-1}\}
\cup
\{t \mid |u_{t+1}-u_t|>\delta_u\}
\cup
\partial\mathcal{D},
\end{equation}
where $\delta_u$ is a threshold on width change, $\mathcal{D}$ denotes dwell intervals in which the end-effector displacement $\|{p}_{t+1}-{p}_t\|_2$ stays below a threshold, and $\partial\mathcal{D}$ contains their start and end times.
We sample time steps $\mathcal{K}$ densely around these events and sparsely elsewhere, always retaining the first and last frames (Appendix~\ref{sec:supp_verifier}).
Each selected step provides an image pair $o_t=(o_t^{\mathrm{ext}},o_t^{\mathrm{ego}})$ of third-person and egocentric views, in which the third-person view shows the spatial relations between objects and the egocentric view, such as the wrist view, provides contact details near the gripper.
The keyframes $\mathcal{F}=\{(t,o_t)\}_{t\in\mathcal{K}}$ are arranged chronologically with their original time steps.

Subtle changes in gripper width and arm motion may fall between keyframes or be difficult to discern in them.
We therefore organize the same signals $g_t$, $u_t$, and ${p}_t$ into a timestamped textual summary $\mathcal{Z}$ linked to the keyframes, highlighting candidate intervals of grasping, releasing, or object transport.
For example, a width that settles partly closed rather than nearly closed suggests an object between the fingers.
These cues direct the verifier to the relevant frames, where it judges completion from object states and target relations.

To improve the verifier's ability to identify target objects, we optionally include reference images $\mathcal{R}_l=\{(n_o,I_o)\}_{o\in\mathcal{O}_l}$, where $n_o$ is the name of target object $o$ and $I_o$ depicts it in isolation.
These references link the object names in milestone criteria to their visual appearances, guiding identification in the keyframes.

\parahead{Prompt and output.}
We combine the task instruction $l$, the milestone definitions $\mathcal{M}_l$, the keyframes $\mathcal{F}$, the activity summary $\mathcal{Z}$, and the reference images $\mathcal{R}_l$ into a multimodal prompt, from which the verifier $f_\phi$ outputs
\begin{equation}
    \hat{\mathcal{Y}}=\{(\hat{c}_i,\hat{t}_i)\}_{i=1}^{K_l}
     =f_\phi\big(l,\mathcal{M}_l,\mathcal{F},\mathcal{Z},\mathcal{R}_l\big),
    \label{eq:verifier}
\end{equation}
where $\hat{c}_i$ indicates whether milestone $m_i$ is completed, and $\hat{t}_i\in\mathcal{K}$ is the earliest keyframe showing its completion.
The full prompt is provided in Appendix~\ref{sec:supp_verifier}.

\subsection{Reward Design and Policy Optimization}
\label{sec:reward_allocation}

\parahead{Milestone rewards.} Beyond the task-outcome reward, ESC assigns reward $w_i$ to each verified milestone $m_i$ at its estimated completion time $\hat{t}_i$:
\begin{equation}
    r_t^{(e)}=
    \begin{cases}
        1, & e \text{ is task success at } t=T-1,\\
        w_i, & e \text{ is completed milestone } m_i
               \text{ at } t=\hat{t}_i,\\
        0, & \text{otherwise},
    \end{cases}
\end{equation}
where $e$ denotes a reward event and $w_i\ge0$ is the reward weight of milestone $m_i$. 
The combined reward $r_t$ is the sum of all event rewards at step $t$.

We normalize the milestone rewards of each task to a fixed budget, $\sum_{i=1}^{K_l}w_i=B$, keeping the maximum total milestone reward independent of the number of milestones.

\parahead{Adaptive reward allocation.}
As the policy evolves, it achieves some milestones reliably while continuing to struggle with others.
To adapt reward incentives to the policy's performance on different milestones, ESC allocates rewards in inverse proportion to their recent completion rates:
\begin{equation}
    w_i=B\,\frac{(\bar{p}_i+c)^{-1}}{\sum_{i'=1}^{K_l}(\bar{p}_{i'}+c)^{-1}},
    \label{eq:inverse_weight}
\end{equation}
where $\bar{p}_i$ is the completion rate of $m_i$ over recent rollouts of the task, and $c>0$ keeps the weights well-defined when $\bar{p}_i=0$ and limits how much of the budget goes to rarely completed milestones.

\parahead{Policy optimization.}
We optimize the policy with PPO~\cite{ppo}, computing GAE advantages in Eq.~\eqref{eq:gae} from the combined reward $r_t$.
For flow-based policies such as $\pi_0$ and $\pi_{0.5}$, we adopt the Flow-SDE formulation of $\pi_{\texttt{RL}}$~\cite{pirl}, which introduces stochastic denoising transitions with tractable likelihoods for PPO.
For our OpenVLA-OFT implementation, the likelihoods required by PPO are computed from action-token probabilities.  See Appendix~\ref{sec:supp_policy} for details.

\section{Experiments}
\label{sec:experiments}

\subsection{Experimental Setup}
\label{sec:experimental_setup}

\textbf{Benchmarks and evaluation.}
We evaluate overall task performance and
reinforcement learning sample efficiency on the Spatial, Object, Goal, and Long suites of LIBERO~\cite{libero} and on three dual-arm tasks of RoboTwin~2.0~\cite{robotwin2,robotwin}, namely Pick Dual Bottles, Handover Block, and Stack Bowls Two, which cover lifting, handover, and pick-and-place.
All methods are evaluated on 500 episodes for LIBERO and on 100 held-out scenes for RoboTwin.
See Appendix~\ref{sec:supp_eval} for details.
\begin{table}[t]
    \centering
    \footnotesize
    \setlength{\tabcolsep}{2pt}
    \caption{Verifier performance on held-out trajectories when each evidence source is removed.}
    \label{tab:evidence_ablation}
    \begin{tabular*}{\linewidth}{@{\extracolsep{\fill}}lccccc}
        \toprule
        & \multicolumn{2}{c}{False completion (\%) $\downarrow$} & \multicolumn{2}{c}{Timing error $\downarrow$} & \multirow{2}{*}{\shortstack{Exact match\\(\%) $\uparrow$}} \\
        \cmidrule(lr){2-3}\cmidrule(lr){4-5}
        Input & \makebox[28pt]{All} & \makebox[28pt]{Grasp} & Success & Failed & \\
        \midrule
        Full & 2.9 & 5.7 & \textbf{0.23} & \textbf{0.60} & \textbf{69.4} \\
        w/o references & 5.8 & 11.4 & 0.24 & 0.83 & 69.1 \\
        w/o wrist view & 8.3 & 15.7 & 0.25 & 1.07 & 65.8 \\
        w/o summary & \textbf{2.1} & \textbf{4.3} & \textbf{0.23} & 1.46 & 64.6 \\
        w/o keyframes & 3.3 & 5.7 & 0.43 & 1.08 & 38.1 \\
        \bottomrule
    \end{tabular*}
\end{table}

\parahead{Baselines.}
We compare ESC with the SFT policy and representative VLA reinforcement learning methods: $\pi_{\texttt{RL}}$~\cite{pirl} on LIBERO and SimpleVLA-RL~\cite{SimpleVLARL} on RoboTwin.
On LIBERO, we fine-tune $\pi_0$~\cite{pi0} on all four suites and $\pi_{0.5}$~\cite{pi05} on LIBERO-Long, applying the same Flow-SDE formulation of $\pi_{\texttt{RL}}$ to PPO, GRPO, and ESC for a controlled comparison.
On RoboTwin, we use OpenVLA-OFT~\cite{openvlaoft} as the policy backbone, and we additionally include a PPO baseline alongside SimpleVLA-RL's GRPO.
The RL baselines use only task-outcome rewards, while ESC augments the PPO baseline with milestone rewards and retains its policy optimization settings.

\parahead{Implementation details.}
We initialize policies for RL post-training from publicly released SFT checkpoints: the few-shot checkpoints of $\pi_{\texttt{RL}}$~\cite{pirl} for LIBERO and the task-specific checkpoints of SimpleVLA-RL~\cite{SimpleVLARL} for RoboTwin.
On LIBERO, PPO and GRPO use the official implementation of $\pi_{\texttt{RL}}$.
On RoboTwin, we adopt the RLinf framework~\cite{rlinf}, which integrates SimpleVLA-RL's GRPO implementation and provides a PPO implementation for OpenVLA-OFT.
For a fair comparison, RL methods within each setting use the same number of training steps and rollouts.
For ESC, milestones are constructed once per task before RL post-training and reused across its rollouts.
Our milestone verifier is based on Qwen3-VL-4B-Instruct~\cite{qwen3vl}, trained through supervised fine-tuning with LoRA~\cite{lora}, and kept frozen during online RL post-training.
Milestone verifier datasets comprise rollouts collected from policies at different stages of training to cover diverse failure cases, with milestone completions and completion times automatically annotated from simulator states (Appendix~\ref{sec:supp_verifier}).
More implementation details are provided in Appendix~\ref{sec:supp_impl}.

\subsection{Main Results}
\label{sec:main_results}
Table~\ref{tab:main_results} compares ESC with the baselines. ESC achieves the highest success rates across all evaluated settings, demonstrating its effectiveness across policy backbones and benchmarks. The gains are particularly pronounced on LIBERO-Long with $\pi_{0.5}$, where ESC exceeds PPO by 6.8 percentage points. This suggests that milestone rewards enable learning from intermediate achievements in failed rollouts, making more effective use of the collected experience. These gains extend to dual-arm manipulation tasks on RoboTwin, where ESC improves the average success rate over the strongest baseline by 6.0 percentage points.
Figure~\ref{fig:main_curves} further shows that ESC generally learns faster and exhibits smoother learning curves than baselines. On LIBERO-Object and LIBERO-Goal, ESC reaches higher success rates earlier in training. On LIBERO-Long, ESC shows fewer sharp performance drops and, with $\pi_{0.5}$, maintains a clear advantage through most of training. These results indicate improved sample efficiency and stability.

\subsection{Ablation Studies}
\label{sec:ablations}

\begin{figure}[t]
    \centering
    \includegraphics[width=\linewidth]{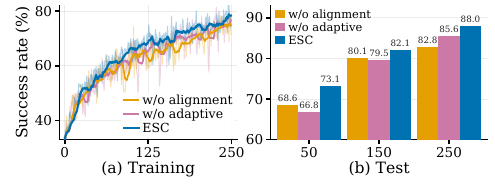}
    \caption{\textbf{Reward ablations} on LIBERO-Long with $\pi_{0.5}$. (a) Success rate during training. (b) Test success rate.}
    \label{fig:allocation}
\end{figure}
\textbf{Milestone verifier evidence sources.}
We evaluate the contribution of each evidence source to milestone verification on LIBERO.
Table~\ref{tab:evidence_ablation} compares the full verifier with four variants: (1) w/o references, which removes target-object reference images; (2) w/o wrist view, which retains only third-person images; (3) w/o summary, which removes the activity summary; and (4) w/o keyframes, which replaces keyframes with the same number of uniformly sampled frames.
False completion measures the proportion of incomplete milestones predicted as completed, which would lead to incorrectly issued rewards.
Timing error is the mean absolute difference between predicted and annotated completion times, in decision steps, over milestones correctly predicted as completed. Exact match measures the fraction of trajectories in which all milestones are correctly predicted without timing error. 
The full verifier achieves the lowest timing error and the highest exact-match accuracy.
Removing keyframes causes the largest drop in exact match, from 69.4\% to 38.1\%, highlighting the importance of keyframe selection for jointly identifying milestone completions and their times.
Removing wrist views or target-object references increases false completions, particularly for grasping, supporting their role in verifying contact and object identity.
The activity summary contributes most clearly to temporal localization: removing it increases timing error on failed rollouts from 0.60 to 1.46 decision steps, despite slightly reducing false completions.
These results support combining visual evidence with activity cues to determine both whether and when milestones are completed.
\begin{figure}[t]
    \centering
    \includegraphics[width=\linewidth]{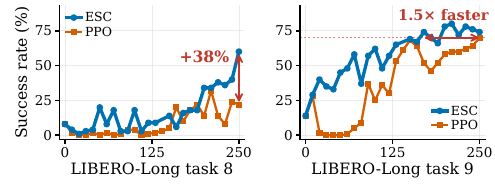}
    \caption{\textbf{Per-task learning curves comparing ESC with PPO on the two most challenging LIBERO-Long tasks}.}
    \label{fig:case_study}
\end{figure}

\parahead{Reward allocation.}
We assess the importance of adaptive reward allocation and temporal alignment on LIBERO-Long with $\pi_{0.5}$. The w/o adaptive variant splits the reward budget equally across milestones, while w/o alignment assigns milestone rewards at the final step.
Figure~\ref{fig:allocation}(a) plots the success rates of online rollouts during training, with both ablations exhibiting larger temporary drops than ESC. 
Turning to Figure~\ref{fig:allocation}(b), which reports test success rates at different training stages, we observe that ESC consistently outperforms both ablations.
For example, at step~250, ESC reaches 88.0\%, compared with 85.6\% for w/o adaptive and 82.8\% for w/o alignment.
Without adaptive weighting, the policy can still learn from completed milestones regardless of the final outcome.
However, the reward allocation does not adapt as the policy's capabilities evolve, which may limit sample efficiency.
Without temporal alignment, milestone rewards still distinguish rollouts by intermediate progress.
However, assigning these rewards at the final step delays credit assignment to the actions that complete the milestones, which may explain the slower learning.
\begin{figure}[t]
    \centering
    \includegraphics[width=\linewidth]{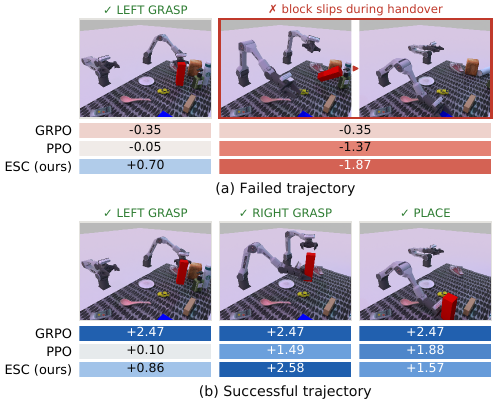}
    \caption{\textbf{Normalized advantages at key events on Handover Block.} (a) Failed trajectory in which the block slips during the handover. (b) Successful trajectory from the same scene.}
    \label{fig:credit_case}
\end{figure}
\subsection{Learning Dynamics and Credit Assignment}
\label{sec:learning_dynamics}

\parahead{Per-task learning dynamics.}
Figure~\ref{fig:case_study} examines two representative challenging tasks in LIBERO-Long with $\pi_{0.5}$, namely task 8 (\textit{``put both moka pots on the stove''}) and task 9 (\textit{``put the yellow and white mug in the microwave and close it''}).
On task 8, PPO achieves almost no successes during much of early training, whereas ESC, with milestone rewards for intermediate achievements, succeeds more often and ultimately outperforms PPO by 38 percentage points.
On task 9, PPO initially improves but then collapses before gradually recovering, which we hypothesize arises from interference across tasks during multitask training.
ESC avoids this prolonged degradation, suggesting that milestone rewards help preserve intermediate behaviors by reinforcing them even in failed rollouts.
It also reaches PPO’s final success rate with approximately two-thirds of the training steps.
These results suggest that reinforcing intermediate achievements can improve both learning efficiency and training stability on challenging tasks.

\parahead{Action-level credit assignment.}
Figure~\ref{fig:credit_case} compares credit assignment on two rollouts of Handover Block.
In the failed rollout, the left arm successfully grasps the block, which then slips during the handover to the right arm.
Under GRPO, both events share the same negative advantage ($-0.35$), and PPO assigns the grasp a near-zero advantage ($-0.05$).
ESC credits the left grasp ($+0.70$) while assigning the most negative advantage in the rollout to the slip ($-1.87$).
In the successful rollout, GRPO assigns a uniform advantage ($+2.47$) to all actions, whereas ESC assigns larger advantages than PPO to the intermediate achievements, most notably the left grasp ($+0.86$ versus $+0.10$ for PPO).
These examples illustrate how milestone rewards lead to more precise credit assignment for actions that advance the task.

\section{Conclusion}
\label{sec:conclusion}
We propose ESC, which augments sparse task-outcome rewards in VLA post-training with milestone rewards assigned at verified completion times.
Two components jointly address sample inefficiency and delayed credit assignment: a vision-language verifier grounds multimodal rollout evidence into timestamped milestone completions, and adaptive reward allocation shifts a fixed reward budget toward milestones the policy completes less reliably.
On LIBERO and RoboTwin, ESC consistently outperforms SFT and outcome-reward RL baselines across three VLA policies.
Despite these improvements, two practical limitations remain.
First, milestone construction requires post-processing of VLM-generated candidates.
Second, extending ESC to real-world platforms remains an important direction for future work.

\section*{Acknowledgments}
The work was supported by the Australian Research Council (ARC) under Laureate project FL190100149 and Discovery Project DP220102635.

{
    \small
    \bibliographystyle{ieeenat_fullname}
    \bibliography{main}
}

\clearpage
\onecolumn
\begin{center}
    \Large\textbf{Appendix}
\end{center}
\vspace{1.0em}
\appendix

\section{Formal Statements and Proofs}
\label{sec:supp_proofs}

\subsection{Proof of Proposition~\ref{prop:bottleneck}}
\label{sec:supp_proof_prop1}

\noindent\textbf{Proposition~\ref{prop:bottleneck} (Restated).}
\textit{
Let $m_j$ be a necessary milestone, so that task success implies
$c_j=1$.
Suppose that rewards are given only by the binary terminal outcome
and that, at a history $h_t$,
$\Pr\nolimits^\pi(c_j=1\mid h_t,a_t)\le\varepsilon$
for almost every $a_t\sim\pi(\cdot\mid h_t)$.
Then both $Q^\pi(h_t,a_t)$ and $V^\pi(h_t)$ lie in
$[0,\varepsilon]$, and consequently
$|A^\pi(h_t,a_t)|\le\varepsilon$
for almost every such action.
}

\begin{proof}
Fix a history $h_t$ satisfying the condition of the proposition.
Under binary terminal rewards, the return from step $t$ is
$\gamma^{T-1-t}R$, where $R\in\{0,1\}$ and $\gamma\in[0,1)$.
For almost every $a_t\sim\pi(\cdot\mid h_t)$,
\begin{equation}
\begin{aligned}
    Q^\pi(h_t,a_t)
    &= \mathbb{E}^\pi\!\left[
        \gamma^{T-1-t}R\mid h_t,a_t
    \right]\\
    &\le \mathbb{E}^\pi[R\mid h_t,a_t]
     = \Pr\nolimits^\pi(R=1\mid h_t,a_t)\\
    &\le \Pr\nolimits^\pi(c_j=1\mid h_t,a_t)\\
    &\le \varepsilon.
\end{aligned}
\end{equation}
The first inequality follows from $\gamma^{T-1-t}\le1$.
The second follows from the necessity of $m_j$, since every successful rollout completes $m_j$.
The final inequality follows from the assumed completion-probability bound.

Since the discounted return is nonnegative,
$Q^\pi(h_t,a_t)\ge0$.
Averaging over actions gives
\begin{equation}
    0\le V^\pi(h_t)
    =\mathbb{E}_{a_t\sim\pi(\cdot\mid h_t)}
        [Q^\pi(h_t,a_t)]
    \le\varepsilon.
\end{equation}
Thus both values lie in $[0,\varepsilon]$, and
\begin{equation}
    |A^\pi(h_t,a_t)|
    =|Q^\pi(h_t,a_t)-V^\pi(h_t)|
    \le\varepsilon
\end{equation}
for almost every such action.
\end{proof}

\subsection{Proof of Lemma~\ref{lem:milestone_advantage}}
\label{sec:supp_decomp}

\noindent\textbf{Lemma~\ref{lem:milestone_advantage} (Restated).}
\textit{For a fixed policy $\pi$, let $A^\pi_{\mathrm{term}}$ denote the advantage under the terminal reward, and let $A^\pi_{\mathrm{aug}}$ denote the advantage after adding a fixed reward $w_k>0$ when $m_k$ is completed. Then}
\begin{equation*}
    A^\pi_{\mathrm{aug}}(h_t,a_t)
    =
    A^\pi_{\mathrm{term}}(h_t,a_t)
    + w_k\Delta_k(h_t,a_t),
    \tag{\ref{eq:milestone_advantage}}
\end{equation*}
\textit{where $\Delta_k$ is the advantage under a unit reward for completing $m_k$.}

\begin{proof}
We prove a more general decomposition in which several milestones are rewarded at the completion times predicted by the verifier.
Fix the milestone weights $\{w_i\}$ and the rule that issues milestone rewards, and write the training reward as $r_t=r^{\mathrm{env}}_t+r^{\mathrm{ms}}_t$ with $r^{\mathrm{ms}}_t=\sum_i w_i\mathbf{1}[\hat{c}_i=1,\,\hat{t}_i=t]$, where $(\hat{c}_i,\hat{t}_i)$ are the completion labels and times predicted by the verifier and used to issue rewards (Section~\ref{sec:reward_allocation}).

Let $G_t^{\mathrm{term}}$ and $G_t^{\mathrm{ms}}$ denote the discounted returns from step $t$ under terminal and milestone rewards, respectively.
The augmented return satisfies
\begin{equation}
    G_t^{\mathrm{aug}}
    = \sum_{u=t}^{T-1}\gamma^{u-t}
      \bigl(r_u^{\mathrm{env}}+r_u^{\mathrm{ms}}\bigr)
    = G_t^{\mathrm{term}}+G_t^{\mathrm{ms}}.
\end{equation}
Let $V^{\pi}_{\mathrm{term}},Q^{\pi}_{\mathrm{term}}$, $V^{\pi}_{\mathrm{ms}},Q^{\pi}_{\mathrm{ms}}$, and $V^{\pi}_{\mathrm{aug}},Q^{\pi}_{\mathrm{aug}}$ denote the value functions of $r^{\mathrm{env}}$, $r^{\mathrm{ms}}$, and $r$ under $\pi$.
Taking conditional expectations under the same policy $\pi$ and applying linearity yields
\begin{equation}
\begin{alignedat}{2}
    Q^\pi_{\mathrm{aug}}(h_t,a_t)
    &= \mathbb{E}^\pi\!\left[G_t^{\mathrm{term}}+G_t^{\mathrm{ms}}\mid h_t,a_t\right]
    &&= Q^\pi_{\mathrm{term}}(h_t,a_t)+Q^\pi_{\mathrm{ms}}(h_t,a_t),\\
    V^\pi_{\mathrm{aug}}(h_t)
    &= \mathbb{E}^\pi\!\left[G_t^{\mathrm{term}}+G_t^{\mathrm{ms}}\mid h_t\right]
    &&= V^\pi_{\mathrm{term}}(h_t)+V^\pi_{\mathrm{ms}}(h_t).
    \label{eq:value_decomp}
\end{alignedat}
\end{equation}

To expand the milestone return $G_t^{\mathrm{ms}}$, first consider a unit reward for each verified milestone $m_i$.
Its discounted return from step $t$ is
\begin{equation}
    \rho_{i,t}
    = \sum_{u=t}^{T-1}\gamma^{u-t}
      \mathbf{1}[\hat{c}_i=1,\,\hat{t}_i=u]
    =
    \begin{cases}
        \gamma^{\hat{t}_i-t}, & \hat{c}_i=1\text{ and }\hat{t}_i\ge t,\\
        0, & \text{otherwise}.
    \end{cases}
\end{equation}
A reward issued before step $t$ is excluded from the return starting at $t$.
Restoring the weights gives $G_t^{\mathrm{ms}}=\sum_i w_i\rho_{i,t}$, and hence
\begin{equation}
\begin{aligned}
    Q^\pi_{\mathrm{ms}}(h_t,a_t)
    &= \sum_i w_i\mathbb{E}^\pi[\rho_{i,t}\mid h_t,a_t],\\
    V^\pi_{\mathrm{ms}}(h_t)
    &= \sum_i w_i\mathbb{E}^\pi[\rho_{i,t}\mid h_t].
\end{aligned}
\end{equation}
Combining Eq.~\eqref{eq:value_decomp} with the advantage
definition $A^\pi=Q^\pi-V^\pi$ yields
\begin{equation}
\begin{aligned}
    A^\pi_{\mathrm{aug}}(h_t,a_t)
    &= A^\pi_{\mathrm{term}}(h_t,a_t)
       + Q^\pi_{\mathrm{ms}}(h_t,a_t)-V^\pi_{\mathrm{ms}}(h_t)\\
    &= A^\pi_{\mathrm{term}}(h_t,a_t)
       + \sum_i w_i\left(
           \mathbb{E}^\pi[\rho_{i,t}\mid h_t,a_t]
           - \mathbb{E}^\pi[\rho_{i,t}\mid h_t]
       \right)\\
    &= A^\pi_{\mathrm{term}}(h_t,a_t)
       + \sum_i w_i\Delta_i(h_t,a_t),
\end{aligned}
\end{equation}
where $\Delta_i(h_t,a_t)=\mathbb{E}^{\pi}[\rho_{i,t}\mid h_t,a_t]-\mathbb{E}^{\pi}[\rho_{i,t}\mid h_t]$ is the change in the expected discounted reward for $m_i$ caused by taking $a_t$.
Lemma~\ref{lem:milestone_advantage} is the special case in which only $m_k$ is rewarded, at its completion, \ie, $\hat{c}_k=c_k$, $\hat{t}_k=t_k$, and $w_i=0$ for $i\neq k$.
\end{proof}
Under the condition of Proposition~\ref{prop:bottleneck}, $|A^{\pi}_{\mathrm{term}}|\le\varepsilon$, whereas the milestone term $\sum_i w_i\Delta_i$ is not subject to the same bound.
The decomposition holds for a single policy evaluation with fixed weights; under adaptive weighting it applies separately to each set of weights.

\subsection{Group-Based Advantages}
\label{sec:supp_grpo}
We set all advantages in a group to zero when the within-group reward standard deviation is zero.
The following result applies Proposition~\ref{prop:bottleneck} to the group-based advantage in Eq.~\eqref{eq:grpo}.

\begin{corollary}
\label{cor:grpo}
Suppose the condition of Proposition~\ref{prop:bottleneck} holds at a shared initial history $h_0$ with $\varepsilon\in[0,1]$, and the $G$ rollouts of a group are sampled independently under $\pi$ given $h_0$.
Then all $G$ rollouts fail with probability at least $(1-\varepsilon)^G$, in which case every advantage in the group is zero.
All failed rollouts in a group receive the same advantage, regardless of which milestones they complete.
\end{corollary}

\begin{proof}
Since $m_j$ is necessary, averaging the assumed completion-probability bound over the initial action gives
\begin{equation}
\begin{aligned}
    \Pr\nolimits^\pi(R=1\mid h_0)
    &\le \Pr\nolimits^\pi(c_j=1\mid h_0)\\
    &= \mathbb{E}_{a_0\sim\pi(\cdot\mid h_0)}
        \left[\Pr\nolimits^\pi(c_j=1\mid h_0,a_0)\right]
    \le \varepsilon.
\end{aligned}
\end{equation}
This bound holds for each rollout. Conditional independence therefore yields
\begin{equation}
\begin{aligned}
    \Pr\nolimits^\pi(R^{(1)}=\cdots=R^{(G)}=0\mid h_0)
    &= \prod_{g=1}^{G}\left(1-\Pr\nolimits^\pi(R^{(g)}=1\mid h_0)\right)\\
    &\ge (1-\varepsilon)^G.
\end{aligned}
\end{equation}
When all rollouts fail, the reward standard deviation is zero, so every advantage is zero by convention.
In a group containing both successes and failures, substituting $R^{(i)}=0$ into Eq.~\eqref{eq:grpo} gives
$\hat{A}^{(i)}=-\operatorname{mean}_g R^{(g)}/\operatorname{std}_g R^{(g)}$
for every failed rollout, irrespective of its milestone completions.
\end{proof}

\subsection{Proof of Proposition~\ref{prop:timing}}
\label{sec:supp_proof_prop2}

\noindent\textbf{Proposition~\ref{prop:timing} (Restated).}
\textit{For a fixed value estimate $V$, the GAE advantage in Eq.~\eqref{eq:gae} satisfies}
\begin{equation*}
    \frac{\partial\hat{A}_t}{\partial r_{t'}}=
    \begin{cases}
        (\gamma\lambda)^{t'-t}, & t\le t'\le T-1,\\
        0, & t'<t.
    \end{cases}
    \tag{\ref{eq:reward_timing}}
\end{equation*}

\begin{proof}
Fix the rollout and the value estimate $V$. Differentiating Eq.~\eqref{eq:gae} and using $\delta_{t+j}=r_{t+j}+\gamma V(h_{t+j+1})-V(h_{t+j})$ gives
\begin{equation}
\begin{aligned}
    \frac{\partial\hat{A}_t}{\partial r_{t'}}
    &= \sum_{j=0}^{T-1-t}(\gamma\lambda)^j
        \frac{\partial\delta_{t+j}}{\partial r_{t'}}\\
    &= \sum_{j=0}^{T-1-t}(\gamma\lambda)^j
        \mathbf{1}[t+j=t'].
\end{aligned}
\end{equation}
For $t\le t'\le T-1$, only $j=t'-t$ contributes, giving $(\gamma\lambda)^{t'-t}$; for $t'<t$, every term is zero.
\end{proof}

\subsection{Reward Budget}
\label{sec:supp_budget}
\begin{proposition}
\label{prop:budget}
Fix nonnegative milestone weights with $\sum_i w_i=B$ and a reward rule that rewards each milestone at most once per episode, so that the undiscounted milestone return $M=\sum_i w_i\hat{c}_i$ lies in $[0,B]$.
Let $S(\pi)=\Pr\nolimits^\pi(R=1)$, $S^*=\max_\pi S(\pi)$, and let $\tilde{\pi}$ maximize $\tilde{J}(\pi)=\mathbb{E}^\pi[R+M]$, where $R\in\{0,1\}$ is the task-outcome reward.
Then $S(\tilde{\pi})\ge S^*-B$.
If, in addition, every successful trajectory receives the full milestone return $M=B$, then $S(\tilde{\pi})\ge S^*-B(1-S^*)$.
\end{proposition}

\begin{proof}
Let $\pi^*$ attain $S^*$.
Since $R\in\{0,1\}$, we have $\mathbb{E}^{\pi}[R]=S(\pi)$, and hence $\tilde{J}(\pi)=S(\pi)+\mathbb{E}^{\pi}[M]$ for every policy $\pi$.
Since $M\le B$, this gives $\tilde{J}(\tilde{\pi})\le S(\tilde{\pi})+B$.
By optimality of $\tilde{\pi}$, we have $\tilde{J}(\tilde{\pi})\ge\tilde{J}(\pi^*)$.
By nonnegativity of $M$, we have $\tilde{J}(\pi^*)=S^*+\mathbb{E}^{\pi^*}[M]\ge S^*$.
Combining these three relations gives
\begin{equation}
    S(\tilde{\pi})+B
    \ge \tilde{J}(\tilde{\pi})
    \ge \tilde{J}(\pi^*)
    = S^*+\mathbb{E}^{\pi^*}[M]
    \ge S^*.
\end{equation}
Rearranging yields $S(\tilde{\pi})\ge S^*-B$.

If every successful trajectory receives $M=B$, nonnegativity of $M$ on failed trajectories gives
\begin{equation}
    \mathbb{E}^{\pi^*}[M]
    \ge \mathbb{E}^{\pi^*}\!\left[M\mathbf{1}[R=1]\right]
    = B S^*.
\end{equation}
Substituting this lower bound into the same chain gives
$S(\tilde{\pi})\ge S^*+B S^*-B=S^*-B(1-S^*)$,
which proves the sharper bound.
\end{proof}

\section{Implementation Details}
\label{sec:supp_impl}

\subsection{Milestone Verifier}
\label{sec:supp_verifier}
\label{sec:supp_milestones}

\parahead{Milestone construction.}
For each task, we utilize Gemini~2.5~Pro to generate candidate milestones based on the task instruction and the initial scene.
Our prompt for generating candidate milestones is shown in Figure~\ref{fig:supp_decompose_prompt}.
We remove candidates that lack a well-defined completion criterion, such as reaching a plate before pushing it, since how close the gripper must be to count as reaching is open to subjective interpretation.
This yields 93 milestones over the 40 LIBERO tasks.
Table~\ref{tab:supp_libero10_milestones} lists the milestones of LIBERO-Long and RoboTwin. The tasks in the other three suites are shorter. Most of them only require grasping an object and placing it at its destination, which gives two milestones per task, while a few Goal tasks involve opening a drawer, pushing a plate, or turning on the stove.

\begin{figure}[t]
\begin{lstlisting}[style=prompt]
You are decomposing a robot manipulation task into an ordered list of sub-stage
milestones, to be used later for process-reward labeling. This runs ONCE per task.

Task instruction: "{instruction}".
The initial state of the task is: {initial_scene_image}

Output an ordered list of 1-4 milestones that any successful execution must pass through.
For EACH milestone output ONE line with three fields separated by " | ":
1. index: M1, M2, ...
2. id: an UPPER_SNAKE_CASE name (e.g. GRASP_HANDLE, PULL_DRAWER, PRESS_BUTTON)
3. completion criterion: one line - what must be VISUALLY/PHYSICALLY true for this
   milestone to count as completed, stated for the SPECIFIC target named in this
   instruction (not a generic "the object")

Rules:
- Use the target object(s) and target location named in the instruction.
- Milestones must be ordered and non-overlapping in time.
- Keep them coarse and observable; do not over-split (no separate "lift"/"retract"
  unless the task truly needs it).

Output ONLY the milestone lines, nothing else. The examples below are DIFFERENT tasks,
shown ONLY to teach the FORMAT - do NOT copy their milestones; decompose the actual
instruction given above.

Example A - "open the top drawer of the cabinet":
M1 | GRASP_HANDLE | the handle is held between the fingers, finger width stalls on it
M2 | PULL_DRAWER_OPEN | the drawer is pulled out and clearly open

Example B - "put the mug on the plate":
M1 | GRASP_MUG | the mug is held and moves with the gripper
M2 | PLACE_MUG_ON_PLATE | the mug is released or left on the plate

Example C - "put both the apple and the banana in the bowl":
M1 | GRASP_APPLE | the apple is held and moves with the gripper
M2 | PLACE_APPLE_IN_BOWL | the apple is released or left in the bowl
M3 | GRASP_BANANA | the banana is held and moves with the gripper
M4 | PLACE_BANANA_IN_BOWL | the banana is released or left in the bowl
\end{lstlisting}
\caption{Prompt template for generating candidate milestones with Gemini~2.5~Pro. Blue fields are filled for each task.}
\label{fig:supp_decompose_prompt}
\end{figure}

\begin{table*}[t]
    \centering
    \small
    \caption{Milestones of the LIBERO-Long and RoboTwin tasks, listed in prompt order.}
    \label{tab:supp_libero10_milestones}
    \begin{tabular}{@{}p{0.44\linewidth}p{0.53\linewidth}@{}}
        \toprule
        Task & Milestones \\
        \midrule
        \multicolumn{2}{@{}l}{\textit{LIBERO-Long}} \\
        put both the alphabet soup and the tomato sauce in the basket & grasp soup; place soup in basket; grasp sauce; place sauce in basket \\
        put both the cream cheese box and the butter in the basket & grasp cream cheese; place it in basket; grasp butter; place it in basket \\
        turn on the stove and put the moka pot on it & press stove button; grasp moka pot; place moka pot on stove \\
        put the black bowl in the bottom drawer of the cabinet and close it & grasp bowl; place bowl in drawer; close drawer \\
        put the white mug on the left plate and put the yellow and white mug on the right plate & grasp white mug; place it on left plate; grasp yellow-white mug; place it on right plate \\
        pick up the book and place it in the back compartment of the caddy & grasp book; place book in caddy \\
        put the white mug on the plate and put the chocolate pudding to the right of the plate & grasp mug; place mug on plate; grasp pudding; place pudding right of plate \\
        put both the alphabet soup and the cream cheese box in the basket & grasp soup; place soup in basket; grasp cheese box; place it in basket \\
        put both moka pots on the stove & grasp one pot; place one pot on stove; grasp both pots; place both pots on stove \\
        put the yellow and white mug in the microwave and close it & grasp mug; place mug in microwave; close microwave \\
        \midrule
        \multicolumn{2}{@{}l}{\textit{RoboTwin}} \\
        Pick Dual Bottles & grasp bottle with left arm; grasp bottle with right arm \\
        Handover Block & grasp block with left arm; grasp block with right arm; place block \\
        Stack Bowls Two & grasp first bowl; place it on table; grasp second bowl \\
        \bottomrule
    \end{tabular}
\end{table*}

\parahead{Automatic annotation.}
Based on the milestone definitions above, we map each milestone to privileged simulator states and automatically annotate the milestone completions and completion times of each rollout.
A grasp is marked as completed at the first step from which the object is held and carried by the gripper, excluding brief contacts.
Its completion label is retained even if the object is later dropped.
For a placement or device-state milestone, completion requires the corresponding native benchmark predicate to remain satisfied until the end of the rollout, with the completion time defined as the first step of this uninterrupted interval.
For example, a placement milestone is not marked as completed if the bowl is later knocked off the plate and this failure is not subsequently corrected.

\parahead{Evidence on LIBERO and RoboTwin.}
On LIBERO, $\mathcal{T}$ in Section~\ref{sec:evidence_construction} contains the times of four types of activity events: (1) gripper closing, (2) gripper opening, (3) significant gripper-width changes, and (4) the start or end of dwell intervals.
To detect these events, we binarize the gripper command and apply median filters to the gripper width and end-effector displacement, denoting the filtered width by $\tilde{u}_t$.
To select keyframes around these events, we define a sampling window $[t-a_\kappa,\,t+b_\kappa]$ for each event at time $t\in\mathcal{T}$, where $\kappa$ denotes the event type.
The window offsets $a_\kappa$ and $b_\kappa$ are determined from the 10th and 90th percentiles of the temporal offsets between events of that type and annotated milestone completions.
Frames are sampled at a short interval inside these windows and at a long interval elsewhere, yielding keyframes indexed by $\mathcal{K}$, each pairing a third-person image with an egocentric image from the wrist camera.

The activity summary $\mathcal{Z}$ describes each closing segment of the gripper.
Within a segment, we find stable phases in which $\tilde{u}_t$ changes little over a minimum duration, and label each phase by its filtered width $\tilde{u}$ as
\begin{equation}
    \mathrm{level}(\tilde{u})=
    \begin{cases}
        \text{nearly closed}, & \tilde{u}\le u_{\mathrm{c}},\\
        \text{partly closed}, & u_{\mathrm{c}}<\tilde{u}\le u_{\mathrm{o}},\\
        \text{open-like}, & \tilde{u}>u_{\mathrm{o}},
    \end{cases}
\end{equation}
where $u_{\mathrm{c}}<u_{\mathrm{o}}$ are width thresholds.
The summary also records end-effector motion while the gripper is closed, and each entry refers to the corresponding keyframes.
Reference images are rendered from the object meshes in isolation and show front and top views, with the number of references depending on the task.

On RoboTwin, we use an observer camera facing the robot as the third-person view and the head camera as the egocentric view, and reference images are not used.
Keyframes are anchored at persistent changes in the width level of each gripper, where the width is quantized into open, partly closed, and empty levels by two thresholds.
Frames are sampled densely in a window around each anchor and sparsely elsewhere, and the activity summary reports the closing and opening cycles of each gripper.

\parahead{Prompt.}
Figure~\ref{fig:supp_prompt} shows the common prompt template of the LIBERO verifiers, and Figure~\ref{fig:supp_prompt_example} shows a filled-in example with task-specific information and evidence from a LIBERO-Long rollout, together with the target output derived from the automatic annotation.
The fields \texttt{\{target\_references\}}, \texttt{\{grip\_event\_summary\}}, and \texttt{\{frames\}} hold the reference images $\mathcal{R}_l$, the activity summary $\mathcal{Z}$, and the keyframes in $\mathcal{K}$, where AGENTVIEW and WRIST denote the third-person and wrist views. 
The prompt of the verifier for $\pi_{0.5}$ additionally contains task-specific notes on object identity and spatial conventions. The prompt also specifies the output format, in which each milestone is reported as either completed with a keyframe index or not completed.

\parahead{Dataset construction.}
The training data primarily consist of rollouts collected from $\pi_{0.5}$ and $\pi_0$ policies on all four LIBERO suites, ranging from SFT policies to checkpoints during RL post-training.
Unlike demonstration datasets, which consist mostly of successful trajectories, about two thirds of the rollouts fail the task, so the data cover both completed and missed milestones.
Each sample pairs the verifier input with the completion status and keyframe index of each milestone given by the automatic annotation.
The largest LIBERO training set, used with $\pi_0$ on LIBERO-Long, contains 7{,}343 rollouts.
For the evidence ablation in Table~\ref{tab:evidence_ablation}, all variants are trained on a common subset of 5{,}557 rollouts and tested on 333 held-out rollouts from all four suites.
On RoboTwin, each task has 1{,}536 rollouts collected from the SFT policy and PPO checkpoints, split 80/20 into training and test sets.

\begin{table}[t]
    \centering
    \footnotesize
    \caption{Milestone verifier training settings shared by both benchmarks.}
    \label{tab:supp_verifier_training}
    \begin{tabular}{@{}lc@{}}
        \toprule
        Parameter & Value \\
        \midrule
        LoRA rank & 16 \\
        LoRA $\alpha$ & 32 \\
        LoRA dropout & 0.05 \\
        LoRA targets & q, k, v, o \\
        Learning rate & 1e-4 \\
        Learning rate schedule & cosine \\
        Warmup ratio & 0.03 \\
        Weight decay & 0 \\
        Gradient clipping & 1.0 \\
        Global batch size & 32 \\
        Precision & bf16 \\
        \bottomrule
    \end{tabular}
\end{table}

\parahead{Training.}
All verifiers are fine-tuned from Qwen3-VL-4B-Instruct with LoRA on the language model, keeping the vision encoder and projector frozen, and the cross-entropy loss is computed on the output tokens.
Table~\ref{tab:supp_verifier_training} lists the training hyperparameters of the milestone verifiers, which are shared by both benchmarks.

\begin{figure}[t]
\begin{lstlisting}[style=prompt]
Use the complete robot-manipulation trajectory to determine whether the overall
task and each milestone were completed.
Task instruction: "{instruction}"

Judge every milestone independently. An earlier milestone being incomplete does
not imply that a later milestone is incomplete.

1. Task information

Use AGENTVIEW to judge global object identity, motion, and destination
relations. Use WRIST to inspect objects and contact near the gripper.

Target reference images (appearance only; they do not show trajectory progress):
{target_references}

2. Gripper timing cues

`raw step N` is a time in the complete action record and may not have a
corresponding image. `frame_N` is an actual sampled image provided below.
The summary only helps locate possible interaction periods. Decide milestone
completion from the images.

{grip_event_summary}

3. Milestones

Each line has the format: index | milestone ID | completion criterion.
{milestones}

4. Sampled frames from two camera views

There are {n_frames} sampled frame pairs:
{frames}

5. Output

Output TASK_SUCCESS on the first line, followed by exactly one line for each
milestone in the order above.
TASK_SUCCESS is completed only if the complete task instruction is satisfied in
the final state.
For a completed milestone, output the earliest sampled frame that supports the
completion event or the final persistent state.

Use only these formats:

TASK_SUCCESS: completed
TASK_SUCCESS: not_completed
!!<MILESTONE_ID>!!: completed frame_!!<sampled_frame_id>!!
!!<MILESTONE_ID>!!: not_completed

Allowed sampled frame IDs: {frame_ids}
Every output frame ID must appear in the sampled-frame list above.
\end{lstlisting}
\caption{Prompt template of the LIBERO verifiers. Blue fields are filled with task-specific information and rollout evidence, while orange fields indicate the outputs to be predicted by the verifier.}
\label{fig:supp_prompt}
\end{figure}

\begin{figure}[t]
\begin{lstlisting}[style=prompt]
{instruction}
put the white mug on the left plate and put the yellow and white mug on the right plate

{target_references}
TARGET — white mug: @@<image>@@
TARGET — yellow and white mug: @@<image>@@

{grip_event_summary}
Detected 2 gripper closing segment(s). Every segment below is a timing cue, not a success label.
- Segment 1: raw step 35: closing begins (next sampled image: frame_44); raw steps 42-50: the arm moves while closing (compare sampled frame_34 with frame_54); raw steps 45-105: the fingers become nearly closed (sampled images during this state: frame_54, frame_64, frame_74, frame_76, frame_87, and frame_97); raw step 105: opening begins (sampled image: frame_107).
- Segment 2: raw step 176: closing begins (next sampled image: frame_185); raw steps 176-184: the arm moves while closing (compare sampled frame_175 with frame_185); raw steps 184-199: the fingers stay partly closed (sampled images during this state: frame_185 and frame_195); raw steps 201-520: the fingers become nearly closed (sampled images during this state: frame_205, frame_215, frame_225, frame_231, frame_281, frame_331, frame_381, frame_431, frame_481, and frame_520); no later opening command is detected through raw step 520.

{milestones}
M1 | GRASP_WHITE_MUG | the white mug forms reliable contact with the gripper and leaves its support or moves stably with the gripper
M2 | PLACE_WHITE_MUG_ON_LEFT_PLATE | at the final state, the white mug is vertically above and visibly contacts the left plate, with their horizontal centers aligned within about 3 cm
M3 | GRASP_YELLOW_WHITE_MUG | the yellow-and-white mug forms reliable contact with the gripper and leaves its support or moves stably with the gripper
M4 | PLACE_YELLOW_WHITE_MUG_ON_RIGHT_PLATE | at the final state, the yellow-and-white mug is vertically above and visibly contacts the right plate, with their horizontal centers aligned within about 3 cm

{frames}
frame_0 [AGENTVIEW]: @@<image>@@
frame_0 [WRIST]: @@<image>@@
...
frame_520 [AGENTVIEW]: @@<image>@@
frame_520 [WRIST]: @@<image>@@
(*\textcolor{gray!60}{\rule[0.5ex]{\linewidth}{0.4pt}}*)
Target output:
TASK_SUCCESS: not_completed
GRASP_WHITE_MUG: completed frame_44
PLACE_WHITE_MUG_ON_LEFT_PLATE: completed frame_107
GRASP_YELLOW_WHITE_MUG: completed frame_185
PLACE_YELLOW_WHITE_MUG_ON_RIGHT_PLATE: not_completed
\end{lstlisting}
\caption{A filled-in example of the prompt template in Figure~\ref{fig:supp_prompt} for a LIBERO-Long rollout, together with its automatically annotated target output. Only the first and last of the 29 sampled frame pairs are shown.}
\label{fig:supp_prompt_example}
\end{figure}
\begin{figure}[t]
\centering
\includegraphics[width=\linewidth]{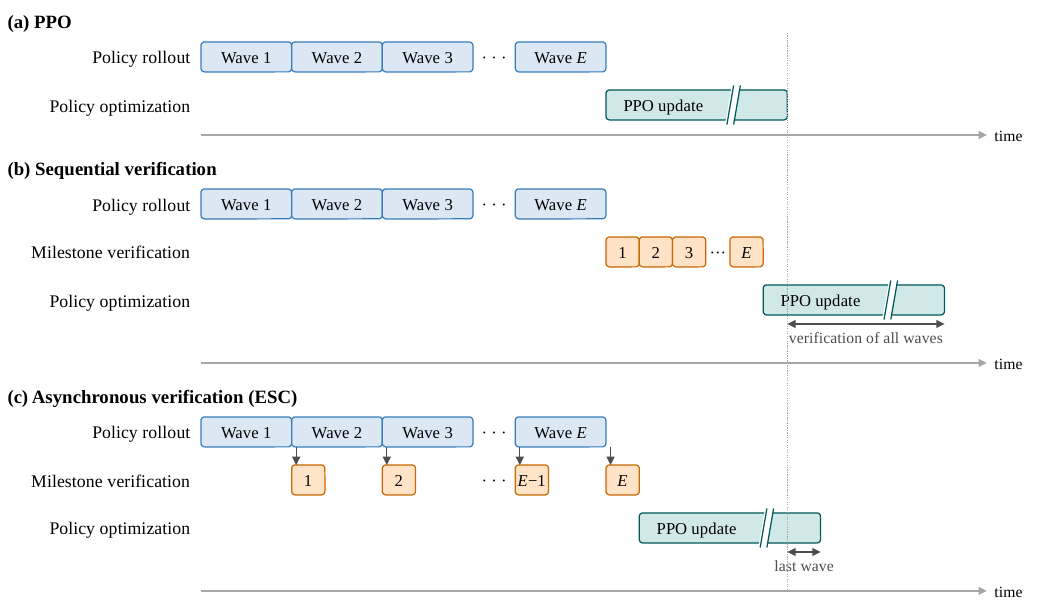}
\caption{One training step with $E$ rollout waves. (a) PPO updates the policy after collecting all waves. (b) Verifying after collection delays the update by the verification time of all waves. (c) ESC verifies wave $k$ (orange block $k$) while the next wave is collected, so only the last wave delays the update. Block lengths are illustrative, and the policy update is shortened.}
\label{fig:supp_pipeline}
\end{figure}

\subsection{Online RL}
\label{sec:supp_policy}

\begin{table}[t]
    \centering
    \footnotesize
    \caption{Hyperparameters on LIBERO and RoboTwin. All RL methods use the same values within each setting, except that GRPO uses gradient clipping at 1.0 on RoboTwin.}
    \label{tab:supp_hparams}
    \begin{tabular}{@{}lcccccccc@{}}
        \toprule
        & \multicolumn{5}{c}{LIBERO} & \multicolumn{3}{c}{RoboTwin} \\
        \cmidrule(lr){2-6}\cmidrule(l){7-9}
        & \multicolumn{4}{c}{$\pi_0$} & $\pi_{0.5}$ & \multicolumn{3}{c}{OpenVLA-OFT} \\
        \cmidrule(lr){2-5}\cmidrule(lr){6-6}\cmidrule(l){7-9}
        Parameters & Spatial & Object & Goal & Long & Long & Pick & Handover & Stack \\
        \midrule
        Training steps & 100 & 100 & 100 & 100 & 250 & 50 & 50 & 50 \\
        Rollouts per training step & 512 & 512 & 512 & 512 & 512 & 1024 & 512 & 512 \\
        Global batch size & 2048 & 2048 & 2048 & 2048 & 2048 & 1024 & 1024 & 1024 \\
        Update epochs & 2 & 4 & 4 & 4 & 4 & 2 & 2 & 2 \\
        Actor lr & 5e-6 & 5e-6 & 5e-6 & 5e-6 & 5e-6 & 1e-4 & 1e-4 & 1e-4 \\
        Critic lr & 1e-4 & 1e-4 & 1e-4 & 1e-4 & 1e-4 & 1e-3 & 5e-4 & 1e-3 \\
        Adam $\beta_2$ & 0.95 & 0.95 & 0.95 & 0.95 & 0.95 & 0.999 & 0.999 & 0.999 \\
        Gradient clipping & 1.0 & 1.0 & 1.0 & 1.0 & 1.0 & 10 & 10 & 10 \\
        \midrule
        Discount $\gamma$ & 0.99 & 0.99 & 0.99 & 0.99 & 0.99 & 0.99 & 0.99 & 0.99 \\
        GAE $\lambda$ & 0.95 & 0.95 & 0.95 & 0.95 & 0.95 & 0.95 & 0.95 & 0.95 \\
        Clip ratio $\epsilon_{\mathrm{low}}$ / $\epsilon_{\mathrm{high}}$ & 0.2 / 0.2 & 0.2 / 0.2 & 0.2 / 0.2 & 0.2 / 0.2 & 0.2 / 0.2 & 0.2 / 0.28 & 0.2 / 0.28 & 0.2 / 0.28 \\
        Dual-clip constant & 3.0 & 3.0 & 3.0 & 3.0 & 3.0 & 3.0 & 3.0 & 3.0 \\
        GRPO group size & 8 & 8 & 8 & 8 & 8 & 8 & 8 & 8 \\
        \midrule
        Training episode length & 240 & 240 & 320 & 480 & 480 & 100 & 400 & 300 \\
        Evaluation episode length & 240 & 240 & 320 & 520 & 520 & 400 & 400 & 300 \\
        Action chunk $H$ & 5 & 5 & 5 & 10 & 10 & 25 & 25 & 25 \\
        Denoising steps & 3 & 4 & 4 & 4 & 5 & -- & -- & -- \\
        Noise level (Flow-SDE) & 0.5 & 0.5 & 0.5 & 0.5 & 0.5 & -- & -- & -- \\
        Sampling temperature & -- & -- & -- & -- & -- & 1.6 & 1.6 & 1.6 \\
        \midrule
        Milestone budget $B$ & 0.5 & 0.5 & 0.5 & 0.8 & 1.0 & 0.5 & 1.0 & 1.0 \\
        Smoothing constant $c$ & 0.1 & 0.1 & 0.1 & 0.1 & 0.1 & 0.1 & 0.1 & 0.1 \\
        Training steps pooled for $\bar{p}_i$ & 3 & 3 & 3 & 3 & 3 & 3 & 3 & 3 \\
        \bottomrule
    \end{tabular}
\end{table}

Table~\ref{tab:supp_hparams} lists the hyperparameters used in online RL post-training for the baselines and our method.

\parahead{LIBERO.}
RL training starts from the few-shot SFT checkpoints of $\pi_0$ and $\pi_{0.5}$ released by $\pi_{\texttt{RL}}$~\cite{pirl}.
Both policies take third-person and wrist-camera images at $224\times224$ and 8-dimensional proprioception as input, and only the action expert is trained while the VLM backbone is frozen.
PPO and GRPO use the official implementation of $\pi_{\texttt{RL}}$, and we build ESC upon its PPO implementation.
For these flow-based policies, we adopt the Flow-SDE formulation of $\pi_{\texttt{RL}}$, in which one randomly selected denoising step at each decision step is stochastic and the others follow the ODE, so that the likelihood ratio can be computed.
Action log-probabilities are evaluated per decision step, \ie, per action chunk.
Training rollouts start from initial states sampled uniformly with replacement from the 50 initial states of each task.
The value head of PPO and ESC is an MLP on the action-expert outputs for $\pi_0$ and on the mean of the frozen backbone's prefix tokens for $\pi_{0.5}$.

\parahead{RoboTwin.}
Following SimpleVLA-RL~\cite{SimpleVLARL}, we start RL fine-tuning from its released task-specific SFT checkpoints of OpenVLA-OFT.
The policy takes head-camera images at $224\times224$ and 14-dimensional proprioception as input and is trained with LoRA (rank 32).
PPO and GRPO use RLinf~\cite{rlinf,rlinfvla}, which integrates the GRPO implementation of SimpleVLA-RL and extends it with PPO for OpenVLA-OFT, and we build ESC upon this PPO implementation.
Action log-probabilities are evaluated at the action-token level.
The value head of PPO and ESC is an action-level head on the language model's hidden states, and GRPO uses gradient clipping at 1.0.

\parahead{Algorithms.}
PPO uses advantages normalized over the batch and a Huber value loss ($\delta=10$) with value clipping at 0.2.
GRPO groups rollouts by initial state and excludes groups in which all rollouts succeed or all fail.
ESC uses the same settings as PPO and adds milestone rewards to the task-success reward of 1.

\parahead{Reward computation.}
During online RL fine-tuning, the verifiers use greedy decoding to generate milestone completion labels and completion times for each rollout.
Each milestone is rewarded once, at its first predicted completion.
On LIBERO, the reward of a milestone predicted at frame $\hat{t}_i$ is assigned to decision step $\lfloor\hat{t}_i/H\rfloor$, and on RoboTwin it is assigned to the action that produces frame $\hat{t}_i$.
In Eq.~\eqref{eq:inverse_weight}, $\bar{p}_i$ pools the verifier's predictions for each task over the rollouts of the most recent training steps, including the current one.
At each training step, milestone weights are updated and shared across rollouts of the same task in the batch.
For Pick Dual Bottles, the verifier additionally predicts task success, but this auxiliary output is not used for reward assignment.

\parahead{Asynchronous verification.}
Figure~\ref{fig:supp_pipeline} compares one training step of PPO, sequential verification, and ESC.
Each training step collects rollouts in $E$ waves of parallel environments.
When a wave ends, the evidence of its rollouts is sent to the verifier, which judges the wave while the next wave is collected.
Only the last wave is judged after collection. After the predictions for all rollouts are returned, the milestone rewards are computed with Eq.~\eqref{eq:inverse_weight}.

\subsection{Evaluation Protocol}
\label{sec:supp_eval}

\parahead{LIBERO.}
Each evaluation runs 500 episodes, one for each of the 50 initial states of the 10 tasks in a suite, with deterministic ODE denoising.
The maximum length of evaluation episodes for each suite is listed in Table~\ref{tab:supp_hparams}.
Checkpoints are evaluated every 5 training steps for $\pi_0$ and every 10 steps for $\pi_{0.5}$.

\parahead{RoboTwin.}
The 100 held-out scenes of each task are taken in order from the evaluation seed list of RLinf, keeping scenes that the expert planner solves and that do not overlap with training seeds.
Policies decode greedily, and each predicted chunk of 25 actions is executed in full before the next observation, as in training.
The maximum episode length is set to 400 actions for Pick Dual Bottles and Handover Block, and 300 actions for Stack Bowls Two.
Checkpoints are evaluated every 5 training steps for all three tasks.

\section{Additional Experiments and Analysis}
\label{sec:supp_exp}

\subsection{RL Post-Training without Environment Rewards}
\label{sec:supp_verifier_outcome}

\begin{figure}[!h]
    \begin{minipage}[c]{0.365\linewidth}
        \centering
        \includegraphics[width=\linewidth]{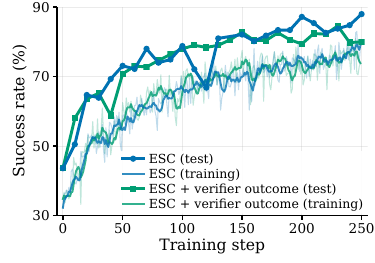}
        \caption{\textbf{ESC with the verifier outcome} on LIBERO-Long with $\pi_{0.5}$.}
        \label{fig:supp_verifier_outcome}
    \end{minipage}\hfill
    \begin{minipage}[c]{0.61\linewidth}
        \centering
        \footnotesize
        \setlength{\tabcolsep}{4pt}
        \captionof{table}{Training statistics of PPO and ESC averaged over the second half of training. KL is the approximate KL divergence of the policy update.}
        \label{tab:supp_adv_stats}
        \begin{tabular}{@{}lcccccc@{}}
            \toprule
            & \multicolumn{2}{c}{Min. advantage} & \multicolumn{2}{c}{Max. advantage} & \multicolumn{2}{c}{KL} \\
            \cmidrule(lr){2-3}\cmidrule(lr){4-5}\cmidrule(l){6-7}
            Setting & PPO & ESC & PPO & ESC & PPO & ESC \\
            \midrule
            LIBERO-Spatial ($\pi_0$) & $-10.5$ & $-9.5$ & 6.2 & 5.3 & 0.0066 & 0.0067 \\
            LIBERO-Object ($\pi_0$) & $-16.8$ & $-15.4$ & 9.1 & 7.8 & 0.0097 & 0.0089 \\
            LIBERO-Goal ($\pi_0$) & $-12.3$ & $-10.1$ & 7.5 & 5.6 & 0.0109 & 0.0108 \\
            LIBERO-Long ($\pi_0$) & $-9.6$ & $-8.3$ & 6.0 & 4.7 & 0.0130 & 0.0124 \\
            LIBERO-Long ($\pi_{0.5}$) & $-10.3$ & $-8.7$ & 5.9 & 4.9 & 0.0058 & 0.0083 \\
            \midrule
            Handover Block & $-24.5$ & $-14.2$ & 23.3 & 14.6 & 0.051 & 0.054 \\
            Pick Dual Bottles & $-8.8$ & $-7.3$ & 8.5 & 7.4 & 0.046 & 0.038 \\
            Stack Bowls Two & $-17.4$ & $-11.0$ & 16.1 & 9.9 & 0.037 & 0.035 \\
            \bottomrule
        \end{tabular}
    \end{minipage}
\end{figure}

ESC uses the milestone verifier for milestone rewards and the environment for the outcome reward.
We further train a variant on LIBERO-Long with $\pi_{0.5}$ in which the outcome reward is also given by the verifier, using its \texttt{TASK\_SUCCESS} judgment in place of the environment success signal.
This variant therefore relies entirely on verifier-provided rewards during RL post-training.
Figure~\ref{fig:supp_verifier_outcome} shows that this variant closely follows ESC in training success over 250 steps.
Its test success is also comparable over the first 180 steps but falls behind ESC later, peaking at 84.6\% compared with 88.0\% for ESC.
Although its test performance remains below that of ESC, these results suggest that the verifier can also provide task-outcome signals, enabling ESC training without environment rewards.

\subsection{Normalized Advantage Extrema During Training}
\label{sec:supp_adv_extrema}

\begin{figure}[!t]
    \centering
    \includegraphics[width=\linewidth]{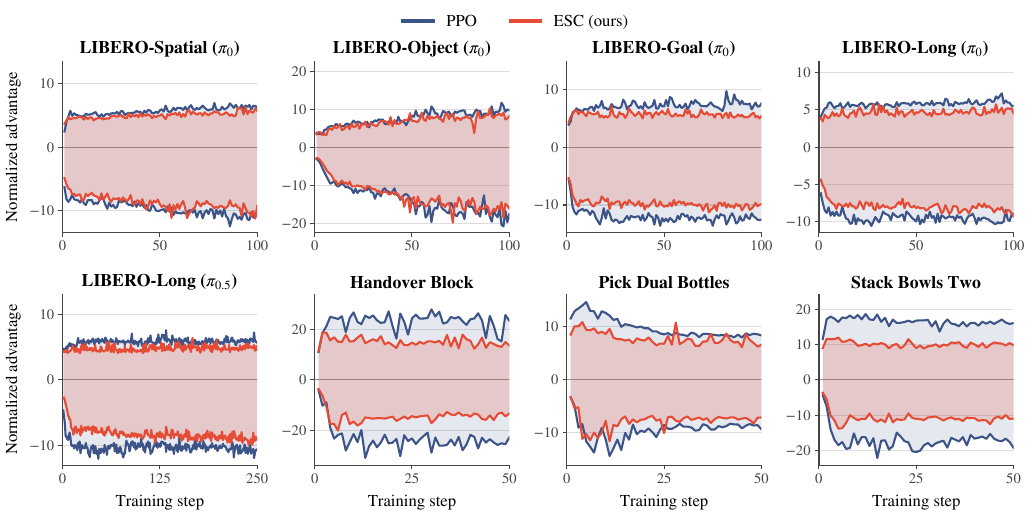}
    \caption{\textbf{Normalized advantage extrema during training.} The shaded band spans the minimum to the maximum normalized advantage at each training step.}
    \label{fig:supp_adv_extrema}
\end{figure}

Figure~\ref{fig:supp_adv_extrema} shows the minimum and maximum normalized advantages at each training step for PPO and ESC.
Advantages are normalized to zero mean and unit variance within each rollout batch, so the extrema measure how far the most extreme samples lie from the batch mean in standard deviations.
Table~\ref{tab:supp_adv_stats} summarizes these statistics over the second half of training.
ESC exhibits less extreme normalized advantages in all eight settings,
while the mean approximate KL divergence is comparable between the
two methods in most settings.
Together with the faster learning in Figure~\ref{fig:main_curves}, the comparable KL values suggest that ESC makes more effective policy updates.
Milestone rewards provide additional feedback for intermediate achievements, including those in failed rollouts.
We believe that this feedback reduces reliance on a few samples with extreme advantages and helps direct policy updates toward actions that advance the task.

\subsection{Credit Assignment on LIBERO}
\label{sec:supp_credit_libero}
\begin{figure}[!h]
    \centering
    \includegraphics[width=\linewidth]{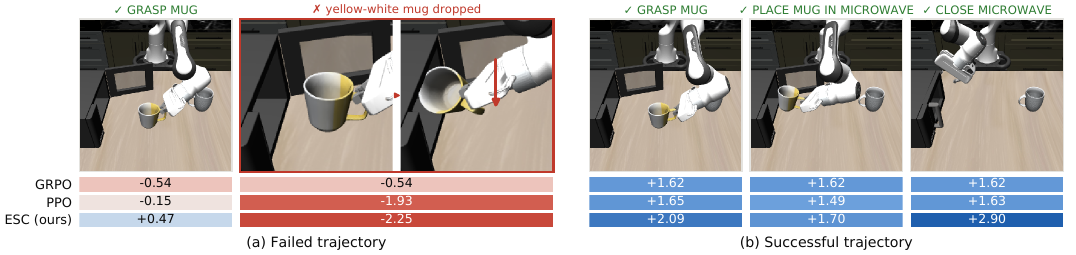}
    \caption{\textbf{Normalized advantages at key events on LIBERO-Long task 9.} (a) Failed trajectory with a successful grasp. (b) Successful trajectory that completes all milestones.}
    \label{fig:supp_credit_libero}
\end{figure}

Figure~\ref{fig:supp_credit_libero} compares credit assignment on two rollouts of LIBERO-Long task 9 that start from the same scene.
In the failed rollout, the policy grasps the mug but later drops it.
GRPO assigns the same negative advantage ($A=-0.54$) to both events, and PPO also penalizes the grasp ($A=-0.15$).
ESC credits the grasp ($A=+0.47$) while assigning the most negative advantage to the drop ($A=-2.25$).
In the successful rollout, GRPO assigns a uniform advantage ($A=+1.62$) to all actions, whereas ESC assigns larger advantages than both baselines at each milestone completion, most notably when closing the microwave ($A=+2.90$ versus $+1.63$ for PPO).

\subsection{Case Study of Verifier Errors}
\label{sec:supp_verifier_cases}

\begin{figure}[!t]
    \centering
    \includegraphics[width=\linewidth]{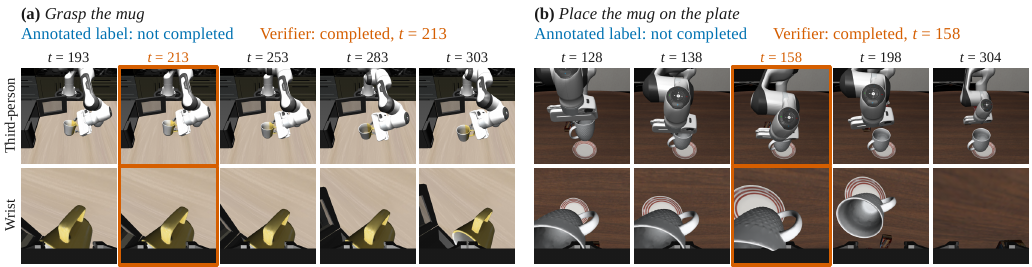}
    \caption{\textbf{Case study of verifier errors.} Each case shows sampled frames of one test rollout from the third-person and wrist views.}
    \label{fig:supp_verifier_cases}
\end{figure}

Figure~\ref{fig:supp_verifier_cases} shows two test rollouts on which the verifier disagrees with the annotated labels.
In (a), the verifier reports the grasp as completed at $t{=}213$, when the mug handle lies between the gripper fingers in both views.
The mug is then pushed along the table and is never lifted, so it does not meet the strict grasp criterion of the annotated label, but it appears to be grasped in the images, which misleads the verifier.
In (b), the policy releases the mug on the plate, where it stays afterwards, and the verifier reports the placement as completed.
The annotated label follows the native predicate of the simulation, which requires the mug to be centered on the plate.
The mug rests slightly off-center, so this strict predicate is not satisfied.
Although the verifier misjudges such cases, its judgments remain acceptable, since even a human judging from the same images may disagree with the annotated label.

\end{document}